\documentclass[letterpaper]{article} 
\usepackage[ccby]{aaai2027}  
\usepackage[hyphens]{url}  
\usepackage{graphicx} 
\usepackage{natbib}  
\usepackage{caption} 
\usepackage{booktabs}
\usepackage{multirow}

\usepackage{amsmath}
\usepackage{amssymb}

\usepackage{framed}
\usepackage{xcolor}
\usepackage{alltt}

\title{Context-Aware Intrinsic Reward for LLM Exploration}
\author{
    Ruiqi Shi,\quad
    Sinno Jialin Pan
}
\affiliations{
    The Chinese University of Hong Kong\\
    rqshi@link.cuhk.edu.hk, sinnopan@cuhk.edu.hk
}

\begin{document}

\maketitle

\begin{abstract}
  Reinforcement Learning (RL) has significantly advanced the capabilities of Large Language Models (LLMs) across a variety of complex tasks. However, RL training for LLMs often suffers from premature convergence to a narrow set of patterns or solutions, which limits the effective exploration of the vast generation space, and restricts further performance gains. In this paper, we propose \textbf{C}ontext-\textbf{a}ware \textbf{I}ntrinsic \textbf{R}eward (CaIR), a method designed to motivate LLMs to discover diverse patterns and solutions. CaIR uses an auxiliary LLM to adaptively cluster training rollouts into distinct pattern groups, with respect to the context or task. Intrinsic rewards are then assigned based on group sizes, thereby encouraging the discovery of novel and diverse behaviors. We conduct experiments across different domains including mathematics, coding, and professional QA. Results show that CaIR effectively alleviates the convergence problem. Notably, CaIR improves Pass@16 on Codeforces by 15.0\%.
\end{abstract}

\begin{links}
    \link{Code}{https://github.com/shi-rq/CaIR}
    \link{Models}{https://huggingface.co/collections/shi-rq/cair}
\end{links}

\section{Introduction}
\label{sec:introduction}

Reinforcement Learning (RL) \citep{rl}, particularly recent advancements in Reinforcement Learning with Verifiable Rewards (RLVR) \citep{o1, r1}, has significantly enhanced the performance of Large Language Models (LLMs) on complex reasoning tasks such as mathematics and programming. However, RL training for LLMs often suffers from premature convergence \citep{a3c}, where the model rapidly settles into a limited set of patterns or solutions during the training process \citep{reasoning_capacity}. This fundamentally restricts LLMs from expanding their reasoning capabilities through sustainable exploration of diverse responses. Therefore, motivating exploration during the RL training process has emerged as a critical challenge for further advancing LLM capabilities.

Exploration has been a critical problem in RL. As a representative example, in the classic game benchmark Montezuma's Revenge, RL agents must navigate through numerous rooms before discovering treasures and obtaining rewards. In similar tasks, the sparse rewards make it difficult for agents to receive sufficient incentive for exploration. Consequently, a series of works have introduced dense intrinsic rewards to drive exploration. Fundamentally, these intrinsic rewards are designed to encourage the discovery of novel observations and states. For example, pseudo-count methods \citep{bellemare2016unifying, cfn} estimate the visitation frequency of states, and reward the agent for exploring less-visited states; forward dynamics methods \citep{schmidhuber1991curious, stadie2015incentivizing, icm} predict the future state given the current state and action, and use the prediction error as an indicator of state novelty.

Following these ideas, recent works have introduced intrinsic rewards to motivate exploration in the RL training of LLMs. i-MENTOR \citep{i-mentor} builds networks with reasoning sequence embeddings as inputs, and adopts Random Network Distillation \citep{rnd} to assess the novelty of the reasoning sequences. MERCI \citep{merci} uses a Coin Flipping Network \citep{cfn} to estimate pseudo-counts and epistemic uncertainty by processing the trajectory embeddings. A notable commonality among such methods is that they reduce ``the novelty of a state (token sequence)'' to ``the novelty of a hidden state (embedding)'', since hidden states of LLMs are often considered a good representation of the token sequence \citep{sentence-bert, qwen3_embedding}.

\begin{figure*}[t]
  \centering
  \includegraphics[width=0.95\textwidth]{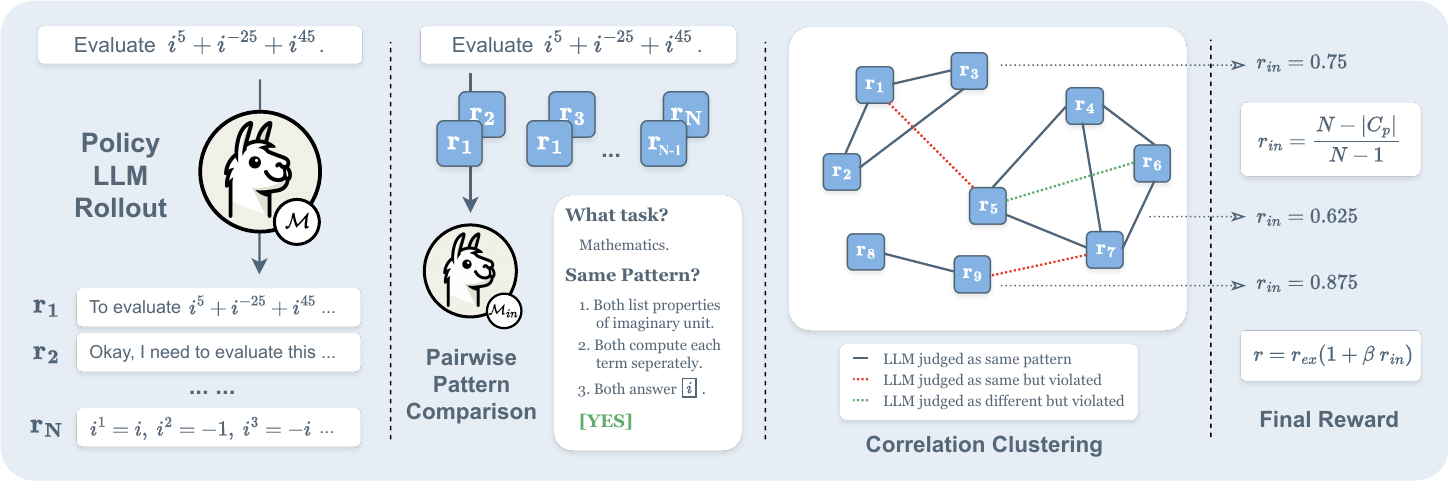}
  \caption{Overview of the Context-aware Intrinsic Reward (CaIR) framework.}
  \label{fig:framework}
\end{figure*}

We argue that such methods, which primarily rely on the novelty of hidden states or latent representations, face significant limitations when applied to LLM generation, since they often provide context-independent measures of novelty. These feature-based approaches typically capture only low-level semantic information and fail to detect context-specific functional differences. For instance, in a coding task, an LLM could obtain intrinsic rewards merely by altering variable or function names. While such changes produce novel embeddings and thus new internal states, they do not affect the functionality of the code. Consequently, the LLM receives a reward for superficial novelty without making meaningful progress toward solving the task. Intrinsic reward mechanisms based on the novelty of hidden states also prove ineffective for thinking models~\citep{o1, r1, qwen3}. In these cases, the thinking portion of the text varies naturally and significantly from one instance to another. Consequently, novelty measured in hidden states often fails to provide a meaningful learning signal, as verified in our later experiments. These examples underscore a fundamental limitation: to be effective, intrinsic rewards cannot be context-agnostic. They must instead be adaptively shaped by the specific goals and functional requirements of the task at hand. This insight motivates our proposal for a Context-aware Intrinsic Reward (CaIR).

To adaptively adjust intrinsic rewards across various contexts, we leverage the strong generalization capabilities of LLMs. During the RL training process, we use an auxiliary LLM to assess the novelty of multiple sampled responses given the same prompt, and then assign intrinsic rewards accordingly. However, directly asking an LLM to score or rank the novelty of multiple responses is unreliable. Therefore, we formulate this objective as a correlation clustering problem \citep{correlation_clustering}, simplifying the task to comparing whether two responses follow the same pattern.

During the rollout phase, we generate multiple responses for each prompt. For each pair of responses, we ask an auxiliary LLM to first determine the task of the prompt, and then reason whether the two responses follow the same pattern.
Since such LLM judgements sometimes lead to inconsistency and violates transitivity (i.e., $A=B, B=C$, but $A \neq C$), we use correlation clustering \citep{correlation_clustering} to provide a logically consistent pattern grouping that violates the minimum number of LLM judgements. This also further improves the robustness of LLM-generated judgements. By cross-checking each pair of responses, the final pattern grouping benefits from mutual consensus, essentially acting as a global voting mechanism \citep{sc-cot, tot}. Once all responses are grouped based on their patterns, we assign higher intrinsic rewards to responses in smaller groups, and normalize them between 0 and 1. These intrinsic rewards are then integrated with the original rewards to form the final reward signal.

We conduct experiments across 3 different domains (mathematics, coding, professional QA), 4 challenging datasets (MATH \citep{math}, AIME2025 \citep{aime2025}, Codeforces \citep{codeforces}, SuperGPQA \citep{supergpqa}), and 3 model scales (1.7B, 4B, 8B), validating that CaIR is effective, robust, and scalable. We experiment on different model families, including both thinking models, Qwen3 \citep{qwen3}, and non-thinking models, Qwen2.5-Coder \citep{qwen2.5-coder}, and Llama-3 \citep{llama3}. In terms of efficiency, we use an auxiliary model as small as 0.6B, and through distillation from a larger model, we ensure that the auxiliary model has sufficient judgement capabilities. Since the auxiliary model does not require scaling up when the policy model is scaled up, the overhead accounts for an even smaller proportion when training on larger models. Additionally, since the number of response rollouts is relatively small, grouping them would be efficient in practice. We further provide extensive analyses, including intrinsic reward dynamics, scalability, comparison with embedding-based clustering methods, sensitivity to intrinsic reward intensity, and computation overhead.

\section{Methodology}
\label{sec:methodology}

CaIR functions by assigning intrinsic rewards to different responses generated from the same prompt, and then integrating them with the original rewards for RL training. Figure \ref{fig:framework} provides an illustration of this process. Specifically, once the policy LLM generates multiple response rollouts, an auxiliary LLM is employed to perform pairwise comparisons, judging whether each pair follows the same pattern given the context. Given these pairwise judgements, we partition the responses into distinct pattern groups via correlation clustering, as detailed in Section \ref{sec:methodology:clustering}. Intrinsic rewards are then assigned based on the size of each pattern group, as described in Section \ref{sec:methodology:intrinsic_reward}. Finally, Section \ref{sec:methodology:integration} describes the integration of these rewards into RL algorithms and training frameworks.

\subsection{Context-aware Intrinsic Reward}
\label{sec:methodology:intrinsic_reward}

In the paradigm of RL training for LLMs \citep{rlhf}, the process of generating a response from an LLM given a prompt is formulated as a reinforcement learning problem, where the model acts as a policy and the prompt serves as the context. For CaIR, we analyze a collection of response rollouts to quantify exploration.

Specifically, after the policy model $\mathcal{M}$ generates $N$ response rollouts $R = \{\mathbf{r}_1, \mathbf{r}_2, \dots, \mathbf{r}_N\}$ for a specific prompt, we group them into a partition $\mathcal{C} = \{C_1, C_2, \dots, C_K\}$ of $R$ based on their context-specific patterns. We define the context-aware intrinsic reward $r_{in}(\mathbf{r}_i)$ for each response $\mathbf{r}_i$ based on the size of its pattern group:
\begin{equation}
    r_{in}(\mathbf{r}_i) = \frac{N - |C_p|}{N - 1} \quad \text{for } \mathbf{r}_i \in C_p,
\end{equation}
where $|C_p|$ denotes the group size of $C_p$. This formulation ensures that responses belonging to smaller groups with less frequent patterns receive higher rewards, thereby encouraging novel and diverse patterns. The reward is normalized such that it ranges from 0 to 1, where 0 indicates that all rollouts follow the same pattern, and 1 indicates that each rollout follows a unique pattern.

To obtain such pattern groups, a straightforward approach is to apply standard clustering algorithms, such as $K$-Means or DBSCAN \citep{dbscan}, to cluster the response embeddings. However, this contradicts our motivation, since embedding-based methods capture semantic similarities rather than functional differences, which is empirically verified in Section~\ref{sec:experiments:comparison_with_embedding_based_clustering}. Therefore, a context-specific method is required to derive pattern groups.

\begin{figure}[t]
  \centering
  \includegraphics[width=0.95\columnwidth]{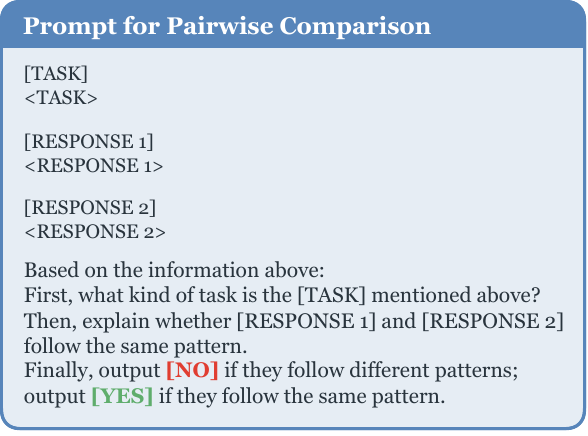}
  \caption{The prompt template used for pairwise comparison by the auxiliary LLM. \texttt{\textless{}TASK\textgreater{}} is replaced with the original prompt, and \texttt{\textless{}RESPONSE 1\textgreater{}} and \texttt{\textless{}RESPONSE 2\textgreater{}} are replaced with the two responses to be compared.}
  \label{fig:prompt_template}
\end{figure}

\subsection{Forming Pattern Groups}
\label{sec:methodology:clustering}

To group sampled responses into distinct patterns, we first employ an auxiliary LLM $\mathcal{M}_{in}$ to perform pairwise comparisons using the prompt template shown in Figure \ref{fig:prompt_template}. In practice, through distillation from a stronger LLM, a lightweight auxiliary model can provide reliable judgements. For a set of $N$ responses sampled from the same prompt, the auxiliary LLM is asked to determine whether each response pair $(\mathbf{r}_i, \mathbf{r}_j)$ follows the same pattern given their context. Let $y_{ij} \in \{0, 1\}$ denote the LLM's judgement, where $y_{ij}=1$ if the auxiliary LLM considers the two responses to follow the same pattern, and $y_{ij}=0$ otherwise. Since an LLM might fail to produce a valid judgement, we introduce a weight $w_{ij} \in \{0, 1\}$, where $w_{ij}=1$ if a valid [YES] or [NO] judgement is obtained, and $w_{ij}=0$ otherwise. Appendix~\ref{sec:appendix:examples_of_pairwise_comparisons} provides examples of the rollouts from $\mathcal{M}$ and the corresponding judgements from $\mathcal{M}_{in}$ on different domains.

However, direct LLM judgements often suffer from inconsistency and may violate the transitivity required for a valid clustering (e.g., the LLM might judge responses $i, j$ and $j, k$ as the same pattern, but $i, k$ as different). To resolve these inconsistencies, we formulate the grouping task as a correlation clustering problem \citep{correlation_clustering}. We seek to find a set of binary variables $x_{ij} \in \{0, 1\}$ that represent the final clustering. To maintain maximum consistency with the initial LLM judgements, we solve this integer linear programming (ILP) problem by minimizing the weighted disagreement with the LLM judgements:
\begin{eqnarray}
    & \min\limits_{x_{ij} \in \{0, 1\}} \!\!&\!\! \sum_{i, j} w_{ij} |x_{ij} - y_{ij}|, \label{eq:correlation_clustering} \\
    & \text{s.t. } \!\!&\!\! x_{ii} = 1, \quad \forall i; \nonumber \\
    & \!\!&\!\! x_{ij} = x_{ji}, \quad \forall i, j; \nonumber \\
    & \!\!&\!\! x_{ij} + x_{jk} - x_{ik} \le 1, \quad \forall i, j, k. \nonumber
\end{eqnarray}
The constraints ensure that the resulting variables $x_{ij}$ define a valid equivalence relation, effectively partitioning the responses into disjoint pattern groups. Specifically, $x_{ii}=1$ ensures reflexivity, $x_{ij}=x_{ji}$ ensures symmetry, and the triangle inequality $x_{ij} + x_{jk} - x_{ik} \le 1$ ensures transitivity.

This is exactly the optimization formulation of the correlation clustering problem introduced by \citet{correlation_clustering}, specifically the version that minimizes disagreements. Since correlation clustering is NP-hard, the original work proposed distinct approximation algorithms that maximize agreements or minimize disagreements. Later, the Pivot Algorithm \citep{pivot_algorithm} further reduced the approximation factor by using a divide-and-conquer approach. While such approximation algorithms are applicable, the problem scale in our setting is relatively small, since the number of sampled responses is typically less than or equal to 16. Therefore, we solve this ILP problem directly.

After solving (\ref{eq:correlation_clustering}), we define the pattern groups using the equivalence classes of the relation defined by $x_{ij}$. For each response $\mathbf{r}_i \in R$, its pattern group is $[\mathbf{r}_i] = \{\mathbf{r}_j \in R \mid x_{ij} = 1\}$, and the final partition of responses is the set of all distinct equivalence classes, $\mathcal{C} = \{[\mathbf{r}_i] : \mathbf{r}_i \in R\}$.

\paragraph{Efficiency} The pairwise comparison of $N$ responses has a complexity of $O(N^2)$, which potentially leads to substantial overhead for LLM generation. However, in practice, the overhead of the judgement process is marginal compared to the overall training process for several reasons:

\begin{enumerate}
  \item For RL algorithms that inherently require multiple rollouts per prompt, such as GRPO \citep{grpo}, a small $N$ is typically sufficient for effective training. Current state-of-the-art LLM practices often use $N \le 16$ \citep{r1, dapo}.
  \item By comparing each response with only $k$ other randomly selected responses, the complexity can be reduced from $O(N^2)$ to $O(kN)$.
  \item The generation process of the auxiliary LLM is highly parallelizable, since all the response pairs can be processed concurrently. This maximizes the utilization of the parallel sampling capabilities of modern LLM serving systems like vLLM \citep{vllm}.
  \item The requests exhibit a high KV Cache hit rate. A large portion of the prompts share identical prefixes. For every $N$ response pairs, the tokens from the beginning of the prompt to \texttt{\textless{}RESPONSE 1\textgreater{}} are the same.
  \item The workload of the inference engine is dominated by the prefilling phase rather than the generation phase, since the prompts are long while the required judgement outputs are brief. Consequently, the GPU memory bandwidth is fully utilized by the prefilling phase.
  \item The auxiliary LLM does not require scaling. When training larger models, the auxiliary LLM can remain a smaller model while still providing valid judgements.
\end{enumerate}

\subsection{Integration with RL Algorithms and Frameworks}
\label{sec:methodology:integration}

After obtaining the partition $\mathcal{C}$ of responses $R$ through pairwise comparisons and correlation clustering, we calculate the context-aware intrinsic reward $r_{in}$ for each response $\mathbf{r}_i \in R$ based on its pattern group size. Combined with the extrinsic reward $r_{ex}$ obtained from the environment, the final reward signal is formulated as:
\begin{equation}
    r = r_{ex} ~ (1 + \beta r_{in}),
\end{equation}
where $\beta$ is a weighting coefficient that controls the intensity of the intrinsic reward. This reward design ensures that the extrinsic reward scale modulates the intrinsic reward magnitude, preventing the model from being misdirected by intrinsic rewards when the response is incorrect. We aim to learn diverse responses while ensuring their correctness.

CaIR can be easily integrated with existing RL algorithms and their advantage estimation methods. For GRPO-like algorithms \citep{grpo}, CaIR naturally aligns with their group-relative design, since these algorithms inherently require sampling multiple rollouts per prompt to estimate advantages through intra-group comparisons. CaIR directly performs pairwise comparisons on these rollouts, and the resulting intrinsic rewards are then applied back to the sampled rollouts. For PPO-like algorithms \citep{ppo}, although LLM RL training typically samples a single rollout per prompt and estimates advantages via a critic model, sampling multiple rollouts in parallel is also a common practice. In such cases, each rollout is processed independently, and altogether they form a large training batch. Consequently, CaIR can compute intrinsic rewards across multiple rollouts and incorporate them into the advantage estimation.

We implement CaIR within the Verl \citep{verl} framework (version 0.7.0.dev) for our RL experiments. Verl utilizes a single controller to coordinate the execution workflow and manage the resource pool. Specifically, each step in the training process consists of three phases: (1) Generation phase, where the actor models generate multiple rollouts; (2) Preparation phase, where critic models compute values, reference models calculate log probabilities, and reward models compute rewards; (3) Training phase, where the actor models and critic models are updated. We insert CaIR immediately after the generation phase, when the KV Cache from the inference engine has been offloaded to the CPU, and the substantial GPU memory it occupied is released. At this stage, we load the auxiliary LLM onto all available GPUs in the resource pool, and utilize the data parallelism mechanism of vLLM \citep{vllm} to generate LLM judgements concurrently. After all the LLM judgements are generated, we solve the correlation clustering problem and calculate the intrinsic rewards. Finally, the auxiliary LLMs are released, and the workflow proceeds to the preparation phase.

\section{Experiments and Analysis}
\label{sec:experiments}

\begin{table*}[t]
  \centering
  \begin{tabular}{lcccccccc}
  \toprule
  \multirow{3}{*}{Method} & \multicolumn{4}{c}{Mathematics} & \multicolumn{2}{c}{Coding} & \multicolumn{2}{c}{Professional QA} \\
  \cmidrule(lr){2-5} \cmidrule(lr){6-7} \cmidrule(lr){8-9}
  & \multicolumn{2}{c}{MATH$^\dagger$} & \multicolumn{2}{c}{AIME2025$^\dagger$} & \multicolumn{2}{c}{Codeforces} & \multicolumn{2}{c}{SuperGPQA} \\
  \cmidrule(lr){2-3} \cmidrule(lr){4-5} \cmidrule(lr){6-7} \cmidrule(lr){8-9}
  & \small Pass@1 & \small Pass@16 & \small Pass@1 & \small Pass@256 & \small Pass@1 & \small Pass@16 & \small Pass@1 & \small Pass@16 \\
  \midrule
  Base Model & 74.3\% & 85.8\% & 14.6\% & 28.9\% & 6.2\% & 17.3\% & 2.2\% & 17.9\% \\
  GRPO       & 88.6\% & 93.2\% & 36.5\% & 67.8\% & 17.0\% & 25.5\% & 32.8\% & 52.0\% \\
  DAPO       & \textbf{89.5\%} & 93.1\% & 41.3\% & 77.4\% & 22.3\% & 34.0\% & 34.1\% & 49.3\% \\
  i-MENTOR   & 88.4\% & 93.2\% & 35.5\% & 68.6\% & 16.1\% & 22.4\% & 33.0\% & 52.6\% \\
  CaIR       & 89.3\% & \textbf{93.5\%} & \textbf{42.2\%} & \textbf{81.6\%} & \textbf{24.1\%} & \textbf{40.5\%} & \textbf{35.5\%} & \textbf{54.2\%} \\
  \bottomrule
  \end{tabular}
  \caption{Main results on different domains and datasets. We evaluate CaIR against various baselines across mathematics, coding, and professional QA tasks. Benchmarks marked with $\dagger$ indicate that the models are only evaluated on these datasets.}
  \label{tab:main_results}
\end{table*}

\subsection{Experiment Setup}
\label{sec:experiments:experiment_setup}

\paragraph{Datasets} We evaluate CaIR on 3 different domains: (1) Mathematics: MATH \citep{math}, AIME2025 \citep{aime2025}, (2) Coding: Codeforces \citep{codeforces}, (3) Professional QA: SuperGPQA \citep{supergpqa}. Details can be found in Appendix~\ref{sec:appendix:datasets}.

\paragraph{Metrics} We use Pass@$k$ as the primary evaluation metric, which estimates the probability that at least one of the $k$ generated samples is correct. To ensure precision and reduce estimation variance, we adopt the implementation introduced in HumanEval \citep{humaneval}:
\begin{equation}
    \text{Pass}@k = 1 - \tbinom{n-c}{k} / \tbinom{n}{k},
\end{equation}
where $n$ is the total number of samples generated per prompt, and $c$ is the number of correct samples among them. We use $n=1024$ for AIME2025, and $n=64$ for all other datasets. During evaluation, we set the maximum sampling length to 8192 tokens, with temperature $\tau=0.6$ and top-$p=0.9$.

\paragraph{Baselines} We compare CaIR with the following baseline methods: (1) \textbf{GRPO} \citep{grpo}, the backbone algorithm used in our experiments; (2) \textbf{DAPO} \citep{dapo}, which encourages exploration through a ``clip-higher'' mechanism. We include it as a non-intrinsic reward baseline and follow their original hyperparameter with $\epsilon_{low}=0.2$ and $\epsilon_{high}=0.28$; (3) \textbf{i-MENTOR} \citep{i-mentor}, a representative intrinsic reward method that encourages exploration through embedding-based novelty. We use the implementation from their official GitHub repository.

\paragraph{Auxiliary Model} To generate reliable pairwise comparison judgements, we fine-tune an auxiliary model Qwen3-0.6B-AUX by distilling from the judgements of Qwen3-32B \citep{qwen3}. We first use Qwen3-32B to generate judgements on response pairs sampled from the training sets of all three domains, and then filter the judgements to keep only those that strictly follow the required output format, i.e., \textit{[TASK] \dots{} [RESPONSE\_1] \dots{} [RESPONSE\_2] \dots{} [Comparison] \dots{} [Judgement] \textless{}[NO]/[YES]\textgreater{}}. Notably, this format filtering step is crucial for ensuring the reliability of the judgements. Otherwise, the training process may be vulnerable to reward hacking. For example, the policy model learns to output responses that trick the auxiliary model into first outputting \textit{[NO]}, and only then reasoning why two responses follow different patterns, thus obtaining falsely high rewards. After filtering the distillation data, we fine-tune Qwen3-0.6B-Base \citep{qwen3} on these filtered judgements to obtain Qwen3-0.6B-AUX. Implementation details of the auxiliary model can be found in Appendix~\ref{sec:appendix:implementation_details:auxiliary_model}.

\subsection{Main Results}
\label{sec:experiments:main_results}

To validate the effectiveness of CaIR, we conduct RL fine-tuning across three distinct domains using various base models. Specifically, for the mathematics domain, we use Qwen3-8B \citep{qwen3} and fine-tune on DAPO-Math-17k \citep{dapo}; for coding tasks, we use Qwen2.5-Coder-7B-Instruct \citep{qwen2.5-coder} and fine-tune on the Codeforces dataset; and for professional QA, we use Llama-3-8B-Instruct \citep{llama3} and fine-tune on the SuperGPQA dataset. These base models come from different model families, covering both thinking and non-thinking models, enabling a comprehensive validation of CaIR. We use $\beta=1.0$, and employ Qwen3-0.6B-AUX as the auxiliary model. To obtain reliable results, we adopt the unbiased and low-variance version of the Pass@$k$ estimator as described in Section \ref{sec:experiments:experiment_setup}. More implementation details about the RL fine-tuning process can be found in Appendix~\ref{sec:appendix:implementation_details:reinforcement_learning}.

As shown in Table \ref{tab:main_results}, CaIR consistently outperforms the GRPO baseline and other exploration-focused methods across a wide range of benchmarks. These results directly validate our core motivation that CaIR effectively alleviates the premature convergence problem by encouraging context-specific functional diversity during the RL process. Compared to vanilla GRPO and other exploration baselines, CaIR achieves notable performance gains on Pass@16 and Pass@256. In particular, i-MENTOR, which encourages novelty based on latent representations, underperforms the GRPO baseline on Codeforces. This contrast reveals that exploration should be guided by context-specific criteria rather than low-level embedding novelty.

\subsection{Intrinsic Reward Dynamics}
\label{sec:experiments:intrinsic_reward_dynamics}

To validate the effectiveness of the proposed intrinsic reward in quantifying and driving exploration, we monitor the dynamics of the intrinsic reward throughout the RL fine-tuning process on the Codeforces dataset. Specifically, we record the average intrinsic reward per training step for different methods. For GRPO, DAPO, and i-MENTOR, the intrinsic rewards are calculated but not integrated into training.

\begin{figure}[t]
  \centering
  \includegraphics[width=0.95\columnwidth]{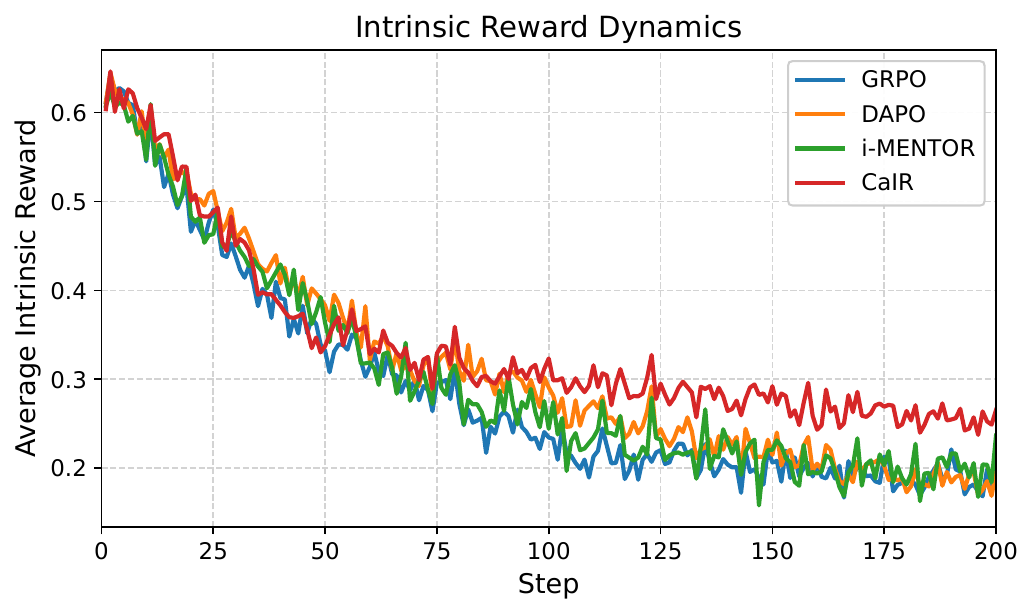}
  \caption{Dynamics of the average intrinsic rewards during RL fine-tuning on the Codeforces dataset.}
  \label{fig:reward_dynamics}
\end{figure}

As shown in Figure \ref{fig:reward_dynamics}, all methods start from a similar level of intrinsic reward and decline together in the early stage of training, as the policy gradually converges. However, in the middle and late stages, CaIR maintains a consistently higher intrinsic reward than all baselines. This indicates that, while the baselines have converged and their context-specific pattern diversity has collapsed, CaIR continues to drive exploration. Such sustained exploration effectively alleviates the premature convergence problem.

\subsection{Scalability}
\label{sec:experiments:scalability}

To validate the scalability of CaIR, we conduct experiments across various model scales. Specifically, we utilize Qwen3-1.7B/4B/8B models. We perform RL fine-tuning on DAPO-Math-17k, and evaluate on AIME2025.
\begin{table}[t]
  \centering
  \setlength{\tabcolsep}{4pt}
  \begin{tabular}{clcc}
  \toprule
  \multirow{2}{*}{Model Size} & \multirow{2}{*}{Method} & \multicolumn{2}{c}{AIME2025} \\
  \cmidrule(lr){3-4}
  & & \small Pass@1 & \small Pass@256 \\
  \midrule
  \multirow{2}{*}{1.7B} & GRPO & 23.4\% & 50.6\% \\
  & CaIR & \textbf{24.3\%} & \textbf{60.3\%} \\
  \midrule
  \multirow{2}{*}{4B} & GRPO & 36.5\% & 66.8\% \\
  & CaIR & \textbf{37.5\%} & \textbf{78.1\%} \\
  \midrule
  \multirow{2}{*}{8B} & GRPO & 36.5\% & 67.8\% \\
  & CaIR & \textbf{42.2\%} & \textbf{81.6\%} \\
  \bottomrule
  \end{tabular}
  \caption{Scalability results of CaIR on AIME2025.}
  \label{tab:scalability}
\end{table}

As shown in Table \ref{tab:scalability}, CaIR achieves consistent improvements in both Pass@1 and Pass@256 across all tested model scales, with Pass@256 gains of +9.7\%, +11.3\%, and +13.8\% for the 1.7B, 4B, and 8B models, respectively. These results validate that CaIR effectively alleviates the premature convergence problem regardless of the model size. Notably, the performance gain becomes more significant as the model size increases. This trend demonstrates that CaIR is highly scalable and yields even greater benefits for larger models.

\subsection{Comparison with Embedding-based Clustering}
\label{sec:experiments:comparison_with_embedding_based_clustering}

To validate our motivation that context-aware novelty is essential, we compare CaIR directly with embedding-based novelty. Specifically, we keep the definition and integration of the intrinsic reward unchanged, and only modify the method for deriving pattern groups. We utilize Qwen3-Embedding-8B \citep{qwen3_embedding} to extract embeddings for the concatenation of each prompt and response sequence, and then apply $K$-Means clustering to these embeddings to obtain pattern groups, with $K=3$. We perform RL fine-tuning on DAPO-Math-17k and evaluate on AIME2025.

As shown in Table \ref{tab:comparison_embedding}, $K$-Means improves Pass@256 but not Pass@1, indicating that embedding-based novelty promotes exploration while hurting the functional correctness of a single response. In contrast, CaIR improves both metrics, showing that functional, context-aware diversity is more critical than low-level latent novelty.
\begin{table}[t]
  \centering
  \begin{tabular}{lccc}
  \toprule
  Metric & GRPO & $K$-Means & CaIR \\
  \midrule
  Pass@1 & 36.5\% & 35.9\% & \textbf{42.2\%} \\
  Pass@256 & 67.8\% & 70.2\% & \textbf{81.6\%} \\
  \bottomrule
  \end{tabular}
  \caption{Comparison between embedding-based clustering and CaIR on AIME2025. The results indicate that $K$-Means promotes exploration but hurts Pass@1.}
  \label{tab:comparison_embedding}
\end{table}

\subsection{Independent Diversity Evaluation}
\label{sec:experiments:diversity_of_correct_solutions}

To verify that the performance gains of CaIR stem from genuinely diverse solutions rather than text-level variations, we measure the diversity of correct solutions with metrics that are independent of the auxiliary model. Specifically, we generate 8 rollouts per prompt on the Codeforces test set with the trained CaIR and GRPO models, keep only the responses that pass all test cases, and compute three metrics: (1) the number of distinct solution patterns per prompt, where the pattern of a response is obtained using the abstract syntax tree (AST) of its extracted program, which approximates program equivalence regardless of naming and formatting; (2) the normalized entropy of the pattern distribution; (3) the distinct 4-gram ratio of the response text.

\begin{table}[t]
  \centering
  \begin{tabular}{lcc}
  \toprule
  Metric & GRPO & CaIR \\
  \midrule
  Distinct correct patterns & 0.69 & \textbf{1.69} \\
  Correct pattern entropy & 0.126 & \textbf{0.298} \\
  Distinct 4-gram ratio & 0.288 & \textbf{0.586} \\
  \bottomrule
  \end{tabular}
  \caption{Diversity of correct solutions on Codeforces, measured by metrics independent of the auxiliary model.}
  \label{tab:solution_diversity}
\end{table}

As shown in Table \ref{tab:solution_diversity}, CaIR substantially outperforms GRPO on all three metrics, discovering 2.45$\times$ more distinct correct solution patterns per prompt, with 2.36$\times$ higher pattern entropy and 2.03$\times$ higher 4-gram diversity. Since these metrics are computed only on verified correct responses and do not rely on the auxiliary model, they provide independent evidence that the Pass@$k$ improvements of CaIR are driven by functional diversity among correct solutions. Moreover, this diversity does not come at the cost of correctness: CaIR also produces more correct responses per prompt, with an average of 1.88 for CaIR vs. 1.36 for GRPO out of 8 rollouts.

\subsection{Ablation Study}
\label{sec:experiments:ablation_study}

To validate the key design choices of CaIR, we conduct ablation experiments on the Codeforces dataset: (1) \textbf{Additive}, which replaces the multiplicative reward integration $r = r_{ex} (1 + \beta r_{in})$ with the additive form $r = r_{ex} + \beta r_{in}$, so that the intrinsic reward is granted regardless of correctness; (2) \textbf{w/o Context}, which replaces the pairwise comparison with the embedding similarity of Qwen3-Embedding-4B \citep{qwen3_embedding}, following DARLING \citep{darling}.

\begin{table}[t]
  \centering
  \begin{tabular}{lccc}
  \toprule
  Method & \small Pass@1 & \small Pass@16 & \small Pass@64 \\
  \midrule
  GRPO        & 17.0\% & 25.5\% & 27.5\% \\
  Additive    & 17.8\% & 31.0\% & 36.3\% \\
  w/o Context & 21.4\% & 34.8\% & 39.5\% \\
  CaIR        & \textbf{24.1\%} & \textbf{40.5\%} & \textbf{46.4\%} \\
  \bottomrule
  \end{tabular}
  \caption{Ablation results on the Codeforces dataset.}
  \label{tab:ablation}
\end{table}

As shown in Table \ref{tab:ablation}, both ablated variants substantially underperform CaIR. For the additive ablation, this confirms that the multiplicative form is a deliberate design. The policy should first exploit correct patterns to secure extrinsic rewards, and only then explore diverse solutions. For w/o Context, embedding similarity rewards surface variation rather than distinct solutions. The policy learns to append lengthy generic explanations after the code, which look novel to the embedding model but add no new solution. This validates that context-aware judgement is a critical component of CaIR.

\subsection{Sensitivity to Intrinsic Reward Intensity}
\label{sec:experiments:sensitivity_to_intrinsic_reward_intensity}
To investigate the impact of intrinsic reward intensity on the effectiveness of CaIR, we experiment with different values of the hyperparameter $\beta$. Table \ref{tab:sensitivity_beta} shows the results on AIME2025 after RL fine-tuning with various $\beta$ values. We observe that significant performance gains are achieved across different $\beta$ values. Furthermore, different nonzero $\beta$ values lead to similar performance. Therefore, a key advantage of CaIR is that it does not require meticulous tuning of $\beta$, which is especially useful for practical implementation.

\begin{table}[t]
  \centering
  \begin{tabular}{lcc}
  \toprule
  Metric & $\beta=0.2$ & $\beta=1.0$ \\
  \midrule
  Pass@1 & 43.2\% & 42.2\% \\
  Pass@256 & 81.2\% & 81.6\% \\
  \bottomrule
  \end{tabular}
  \caption{Results with different $\beta$ on AIME2025.}
  \label{tab:sensitivity_beta}
\end{table}

\subsection{Computation Overhead}
\label{sec:experiments:computation_overhead}

\begin{figure}[t]
  \centering
  \includegraphics[width=0.915\columnwidth]{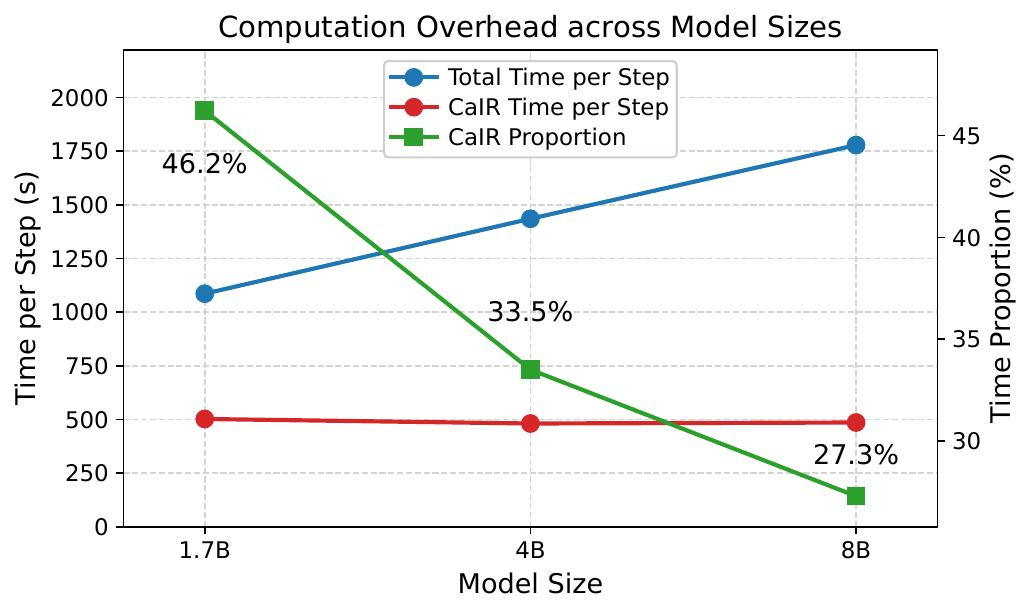}
  \caption{Computation cost of CaIR across model sizes.}
  \label{fig:overhead}
\end{figure}

To quantify the additional computation introduced by CaIR, we measure the per-step wall-clock time across different model scales (1.7B, 4B, 8B). Experiments are conducted on 8 NVIDIA H200 GPUs, using DAPO-Math-17k as the training dataset, and Qwen3-0.6B-AUX as the auxiliary model. Figure \ref{fig:overhead} reports the total time per step, the time spent on computing CaIR at each step, and the proportion of time spent on CaIR at each step.

As shown in Figure \ref{fig:overhead}, the time spent on CaIR remains nearly constant across all three scales, since the auxiliary model can be kept at a fixed size, independent of the policy model scale. Consequently, the proportion of time spent on CaIR decreases as the policy model scales up. This trend benefits the training of large policy models, since the cost of CaIR is expected to take up a more insignificant proportion.

\section{Related Work}

\paragraph{Intrinsic Rewards for RL Exploration} Recent research on RL exploration has emphasized intrinsic reward as a mechanism for motivating exploration. Count-based methods estimate the visitation frequency of states and encourage the exploration of novel states. These methods were originally developed for tabular settings \citep{strehl2008analysis}, and then extended to high-dimensional spaces by estimating pseudo-counts via density or variance modeling \citep{bellemare2016unifying, ostrovski2017count, machado2020count, cfn}. Dynamics-based methods require the agent to predict environment dynamics, and intrinsic rewards are assigned based on prediction error, which reflects the agent's degree of uncertainty regarding environment transitions. Forward dynamics methods \citep{schmidhuber1991curious, stadie2015incentivizing, icm} predict the subsequent state given the current state and action; Inverse dynamics methods \citep{icm, haber2018learning} predict the action taken given the state transition; \citet{ride} further incorporates state transitions. Other works focus on challenges introduced by intrinsic reward methods, such as exploring stochastic environments \citep{rnd} or enabling lifelong exploration \citep{ngu, agent57}.

\paragraph{RLVR and the Convergence Problem} Recent advancements in Reinforcement Learning with Verifiable Rewards (RLVR), such as OpenAI o1 \citep{o1} and DeepSeek R1 \citep{r1}, have significantly expanded the reasoning boundaries of LLMs. However, studies have shown that RL training often leads the model's outputs to converge into a narrow set of solutions or patterns \citep{reasoning_capacity}. This phenomenon is also referred to as the ``sharpening'' effect of RL \citep{zhang2025survey}, which suggests that correct patterns already exist within the pre-trained model \citep{liu2025ml, setlur2025e3}, and the RL training process primarily amplifies a subset of these existing patterns rather than discovering new ones \citep{echo_chamber}.

Recent studies have attempted to address this problem through various approaches. One line of work starts from an entropy perspective, based on the observation that a small number of high-entropy pivot tokens determine the reasoning capability of LLMs \citep{wang2025beyond}. By focusing on training high-entropy tokens \citep{wang2025beyond} or employing entropy-based regularization \citep{cheng2025reasoning}, these methods encourage the exploration of critical pivot tokens. Another line of work introduces intrinsic rewards. By rewarding novel latent representations of model responses, these methods encourage the exploration of diverse responses \citep{bougie2024exploring, i-mentor, merci, cde}. In addition, DAPO \citep{dapo} expands the boundaries in the advantage clipping technique to encourage policy exploration; XRPO \citep{bamba2025xrpo} incorporates exploration into similar history response pairs based on embeddings; ICPO \citep{wang2025icpo} encourages the exploration of low-probability responses by comparing response probabilities within a group. All of the above methods either are based on latent representations, or encourage local semantic novelty, which may be irrelevant to the diversity of the actual task, motivating our proposal of CaIR.

\section{Conclusion}
\label{sec:conclusion}

In this paper, we propose Context-aware Intrinsic Reward (CaIR), a novel method designed to address the premature convergence problem in RL training for LLMs. By shifting from low-level embedding novelty to high-level context-aware pattern discovery, CaIR effectively encourages LLMs to explore diverse response patterns. We introduce an auxiliary LLM to cluster response rollouts into distinct groups based on their patterns. By assigning intrinsic rewards to rare patterns, CaIR drives sustained exploration and improves training outcomes. Extensive experiments across 3 domains demonstrate that CaIR improves performance and alleviates the convergence problem. Further experiments and analyses confirm the scalability, robustness and efficiency of CaIR.

\section*{Acknowledgments}
The research work described in this paper was conducted in the JC STEM Lab of Machine Learning and Symbolic Reasoning funded by The Hong Kong Jockey Club Charities Trust.

\bibliography{references}

\clearpage
\appendix

\section{Datasets}
\label{sec:appendix:datasets}

We conduct experiments on three domains including mathematics, coding, and professional QA, with five datasets:

\begin{itemize}
  \item \textbf{DAPO-Math-17k} \citep{dapo}: The verified mathematics dataset proposed in DAPO, consisting of 17K prompts, each paired with an integer answer. We use it as the training set for the mathematics domain.

  \item \textbf{MATH} \citep{math}: A mathematics dataset containing 12500 challenging competition-level problems. We use its 5000-problem test set for evaluation.

  \item \textbf{AIME2025} \citep{aime2025}: A mathematics benchmark containing 30 problems from the 2025 American Invitational Mathematics Examination I \& II, with 15 problems in each part. We evaluate on all 30 problems.

  \item \textbf{Codeforces} \citep{codeforces}: A coding dataset featuring Codeforces problems collected by the Open R1 team. We use the verifiable subset containing 8760 problems, with 8338 assigned to the training set and 422 to the test set. A response is evaluated as correct if the extracted code passes all test cases.

  \item \textbf{SuperGPQA} \citep{supergpqa}: A dataset designed to evaluate graduate-level knowledge and reasoning capabilities across 285 disciplines, including science, engineering, medicine, literature, etc. The dataset contains 26529 problems in total. We randomly select 2000 problems for testing using a fixed random seed, with the remaining 24529 problems used for training.
\end{itemize}

\section{Implementation Details}
\label{sec:appendix:implementation_details}

We conduct all experiments on 8 NVIDIA H200 GPUs and 256 AMD EPYC 9555 CPUs, running Ubuntu 22.04 LTS. Our implementation is based on verl 0.7.0 with vLLM 0.10.2, PyTorch 2.8.0 (CUDA 12.6), Transformers 4.55.2, and PuLP 3.3.0, on Python 3.12. Implementation details for the auxiliary model and the RL fine-tuning are provided below.

\subsection{Auxiliary Model}
\label{sec:appendix:implementation_details:auxiliary_model}

The auxiliary model Qwen3-0.6B-AUX is obtained by distilling pairwise comparison judgements from Qwen3-32B \citep{qwen3}. We construct the distillation data in three steps. First, for each prompt in the training sets of the three domains, we sample a pair of responses with Qwen3-32B for mathematics and professional QA, and by Qwen2.5-Coder-32B-Instruct for coding. Second, we fill the pairwise comparison template shown in Appendix~\ref{sec:appendix:implementation_details:prompts}, and use Qwen3-32B to generate judgements. Third, we keep only the judgement part that strictly follows the required output format, i.e., \textit{[TASK] \dots{} [RESPONSE\_1] \dots{} [RESPONSE\_2] \dots{} [Comparison] \dots{} [Judgement] \textless{}[NO]/[YES]\textgreater{}}. Finally, we fine-tune Qwen3-0.6B-Base \citep{qwen3} on these filtered judgements to obtain Qwen3-0.6B-AUX. The hyperparameters are summarized in Table~\ref{tab:aux_sft_configuration}.

\begin{table}[ht]
  \centering
  \begin{tabular}{lc}
  \toprule
  Hyperparameter & Value \\
  \midrule
  \textit{Judgement Generation} & \\
  Sampling Temperature  & 1.0 \\
  Top-$p$               & 1.0 \\
  Judgement Dataset Size & 20555 \\
  \midrule
  \textit{Supervised Fine-tuning} & \\
  Learning Rate         & 1e-5 \\
  Batch Size            & 64 \\
  Total Training Epochs & 3 \\
  Optimizer             & AdamW \\
  LR Scheduler          & Cosine \\
  \bottomrule
  \end{tabular}
  \caption{Configuration for distilling the auxiliary model.}
  \label{tab:aux_sft_configuration}
\end{table}

\subsection{Reinforcement Learning}
\label{sec:appendix:implementation_details:reinforcement_learning}

The hyperparameters used during the RL training process are summarized in Table~\ref{tab:rl_configuration}. For CaIR, the intrinsic reward intensity $\beta$ is set to 1.0 as default. The LLM judgements are generated greedily. We use PuLP to solve the optimization problem. Regarding random seeds, model initialization uses the framework default seed of 42, and the SuperGPQA train/test split is generated with a fixed seed of 404; rollout generation and data shuffling are stochastic, and we control the resulting sampling variance by estimating Pass@$k$ with the unbiased estimator over $n$ samples per prompt.

\begin{table}[ht]
  \centering
  \begin{tabular}{lc}
  \toprule
  Hyperparameter & Value \\
  \midrule
  \textit{Fine-tuning} & \\
  Advantage Estimator        & GRPO \\
  Rollout Group Size         & 8 \\
  KL Coefficient             & 0.0 \\
  Low Clip Ratio             & 0.2 \\
  High Clip Ratio            & 0.28 \\
  Parallel Training Strategy & FSDP2 \\
  Optimizer                  & AdamW \\
  Learning Rate              & 1e-6 \\
  LR Scheduler               & Cosine \\
  Total Training Steps       & 200 \\
  Train Batch Size           & 512 \\
  Mini-batch Size            & 64 \\
  Micro-batch Size per GPU   & 4 \\
  \midrule
  \textit{Rollout} & \\
  Rollout Engine             & vLLM \\
  vLLM TP Size               & 1 \\
  vLLM DP Size               & 8 \\
  vLLM GPU Utilization       & 0.8 \\
  Sampling Temperature       & 1.0 \\
  Max Prompt Length          & 2048 \\
  Max Response Length        & 4096 \\
  \bottomrule
  \end{tabular}
  \caption{Configuration of RL experiments.}
  \label{tab:rl_configuration}
\end{table}

\subsection{Prompts}
\label{sec:appendix:implementation_details:prompts}

The prompt templates are shown below:

\vspace{0.5em}
\noindent\textbf{MATH / AIME2025}
\begin{framed}
\noindent\texttt{\textless{}Question\textgreater{} Let's think step by step and output the final answer within \textbackslash{}boxed\{\}}
\end{framed}

\vspace{0.5em}
\noindent\textbf{SuperGPQA}
\begin{framed}
\noindent\texttt{Question: \\ \textless{}Question\textgreater{} \\ \\[8pt] Options: \\ A. \textless{}Option A\textgreater{} \\ B. \textless{}Option B\textgreater{} \\ $\cdots$ \\ J. \textless{}Option J\textgreater{} \\ \\[8pt] Please think step by step and output the final answer letter within \textbackslash{}boxed\{\}}
\end{framed}
\vspace{5em}

\vspace{0.5em}
\noindent\textbf{Codeforces}
\begin{framed}
\noindent\texttt{You will be given a programming question and will generate a correct Python program that matches the specification and passes all tests. \\[8pt] Question: \\ Title: \textless{}Title\textgreater{} \\ Description: \\ \textless{}Description\textgreater{} \\ Input Format: \\ \textless{}Input Format\textgreater{} \\ Output Format: \\ \textless{}Output Format\textgreater{} \\ \\[8pt] Read the inputs from stdin solve the problem and write the answer to stdout (do not directly test on the sample inputs). Enclose your code within delimiters as follows. \\[8pt] \textasciigrave\textasciigrave\textasciigrave python \\ \# YOUR CODE HERE \\ \textasciigrave\textasciigrave\textasciigrave}
\end{framed}

\vspace{0.5em}
\noindent\textbf{Pairwise Comparison Template}
\begin{framed}
\noindent\texttt{\# [TASK] \\ \textless{}TASK\textgreater{} \\[8pt] \# [RESPONSE 1] \\ \textless{}RESPONSE\_1\textgreater{} \\[8pt] \# [RESPONSE 2] \\ \textless{}RESPONSE\_2\textgreater{} \\ \\[8pt] \# Instruction \\[8pt] Based on the information above: \\ First, what kind of task is the [TASK] mentioned above? \\ Then, explain whether [RESPONSE 1] and [RESPONSE 2] follow the same pattern. \\ Finally, output [NO] if they follow different patterns; output [YES] if they follow the same pattern. \\ \\[8pt] Answer in the following format: \\[8pt] [TASK] \\ \textless{}analyze TASK\textgreater{} \\[8pt] [RESPONSE\_1] \\ \textless{}analyze RESPONSE\_1\textgreater{} \\[8pt] [RESPONSE\_2] \\ \textless{}analyze RESPONSE\_2\textgreater{} \\[8pt] [Comparison] \\ \textless{}compare whether RESPONSE\_1 and RESPONSE\_2 follow the same pattern given the context of the TASK\textgreater{} \\[8pt] [Judgement] \\ \textless{}[NO] or [YES]\textgreater{}}
\end{framed}

\section{Capability Expansion}
\label{sec:appendix:capability_expansion}

To examine whether CaIR expands the capability of the base model rather than only sharpening its existing patterns, we evaluate the performance at different Pass@$k$. Results on Codeforces in Table~\ref{tab:capability_expansion} show that, while GRPO is amplifying certain patterns of the base model (as was found by \citealt{reasoning_capacity}), CaIR is able to explore more solutions at large $k$.

\begin{table}[ht]
  \centering
  \begin{tabular}{lcccc}
  \toprule
  Method & \small Pass@1 & \small Pass@4 & \small Pass@16 & \small Pass@64 \\
  \midrule
  Base Model & 6.2\% & 10.9\% & 17.3\% & 22.5\% \\
  \midrule
  GRPO & 17.0\% & 24.2\% & 25.5\% & 27.5\% \\
  \quad $\Delta$ & +10.8\% & +13.3\% & +8.2\% & +5.0\% \\
  \midrule
  CaIR & \textbf{24.1\%} & \textbf{34.0\%} & \textbf{40.5\%} & \textbf{46.4\%} \\
  \quad $\Delta$ & +17.9\% & +23.1\% & +23.2\% & +23.9\% \\
  \bottomrule
  \end{tabular}
  \caption{Pass@$k$ on Codeforces at different $k$. $\Delta$ denotes the improvement over the base model.}
  \label{tab:capability_expansion}
\end{table}

\section{Examples of Pairwise Comparisons}
\label{sec:appendix:examples_of_pairwise_comparisons}

We illustrate how the auxiliary model differentiates between response patterns with two concrete examples from the MATH \citep{math} and Codeforces \citep{codeforces} datasets.

Figure~\ref{fig:pairwise_comparison_math} is an inclusion-exclusion problem from the MATH dataset. Response~1 and Response~2 solve it with different section headings and different notation. The auxiliary model determines that the two responses differ only in format while sharing the same core reasoning, and thus judges them as the same pattern ([YES]).

Figure~\ref{fig:pairwise_comparison_codeforces} is a competitive-programming problem from the Codeforces dataset. Response~1 solves it by brute force, while Response~2 uses a queue-based search over reachable states. The auxiliary model determines that, in the context of coding, these are two fundamentally different approaches, and judges them as different patterns ([NO]).

\section{Licenses}
\label{sec:appendix:scientific_artifacts}

The licenses of the artifacts used in this work are as follows. Among the models, Qwen3 and Qwen2.5-Coder are released under the Apache-2.0 license, and Llama-3 under the Meta Llama~3 Community License. Among the datasets, DAPO-Math-17k is released under the Apache-2.0 license, MATH under the MIT license, the AIME2025 dataset (OpenCompass version) under the MIT license, Codeforces under the CC~BY~4.0 license, and SuperGPQA under the ODC-BY license. The frameworks verl and vLLM are released under the Apache-2.0 license, and PuLP under the MIT license. Our use of all these artifacts complies with their respective license terms.

\begin{figure*}[t]
  \centering
  \small

  \textbf{Task (MATH)} \\
  \fbox{\begin{minipage}{0.96\textwidth}
  Every student in the senior class is taking history or science and 85 of them are taking both. If there are 106 seniors taking history and 109 seniors taking science, how many students are in the senior class? Let's think step by step and output the final answer within \textbackslash{}boxed\{\}.
  \end{minipage}}

  \vspace{0.08in}

  \begin{minipage}[t]{0.48\textwidth}
  \textbf{Response 1} \\
  \texttt{\textless{}think\textgreater{}} Okay, let me try to figure out this problem. \dots{} this sounds like a classic inclusion-exclusion principle problem. Let me recall: the formula for the union of two sets is $|A \cup B| = |A| + |B| - |A \cap B|$. \dots{} Let $H$ be the set of students taking history. Let $S$ be the set of students taking science. We are told that $|H| = 106$, $|S| = 109$, and $|H \cap S| = 85$. \dots{} Wait, let me check again. The number taking only history is $106 - 85 = 21$, and only science is $109 - 85 = 24$. Then total students are $21 + 24 + 85 = 130$. Yep, same answer. \texttt{\textless{}/think\textgreater{}}

  To determine the total number of students in the senior class, we apply the \textbf{principle of inclusion-exclusion} for two sets. This principle is useful when we want to find the total number of elements in the union of two sets, accounting for overlaps.

  \textbf{Step 1: Define the sets and given values}\\
  Let:\\
  \textbullet\ $H$ be the set of students taking \textbf{history}.\\
  \textbullet\ $S$ be the set of students taking \textbf{science}.\\
  We are given:\\
  \textbullet\ $|H| = 106$ (students taking history)\\
  \textbullet\ $|S| = 109$ (students taking science)\\
  \textbullet\ $|H \cap S| = 85$ (students taking both history and science)

  \textbf{Step 2: Apply the inclusion-exclusion principle}\\
  The total number of students in the senior class is the number of students taking \textbf{either history or science or both}:
  $$\textcolor{red}{|H \cup S| = |H| + |S| - |H \cap S|}$$
  Substitute the known values:
  $$|H \cup S| = 106 + 109 - 85 = 130$$

  \textbf{Final Answer}
  $$\boxed{130}$$
  \end{minipage}
  \hfill
  \begin{minipage}[t]{0.48\textwidth}
  \textbf{Response 2} \\
  \texttt{\textless{}think\textgreater{}} Okay, so I need to figure out how many seniors there are in total. \dots{} this sounds like a classic inclusion-exclusion problem. Let me recall the formula for two sets. The formula is: Total = (Number in History) + (Number in Science) - (Number in both). \dots{} So let me plug in the numbers. Total $= 106 + 109 - 85$. $106 + 109$ is 215. Then subtract 85. $215 - 85$ is 130. \dots{} Number in History: 106, which includes those taking both. So total unique students are $106 + 109 - 85 = 130$. Yep, that seems right. \texttt{\textless{}/think\textgreater{}}

  To determine the total number of students in the senior class, we use the \textbf{principle of inclusion and exclusion} for two sets.

  \textbf{Given:}\\
  \textbullet\ Number of students taking \textbf{History} $= 106$\\
  \textbullet\ Number of students taking \textbf{Science} $= 109$\\
  \textbullet\ Number of students taking \textbf{both} History and Science $= 85$\\
  \textbullet\ Every student is taking \textbf{either History or Science} (no one is taking neither)

  \textbf{Formula:}
  $$\textcolor{red}{\text{Total} = (\text{History}) + (\text{Science}) - (\text{Both})}$$
  $$\text{Total} = 106 + 109 - 85 = 130$$

  \textbf{Final Answer:}
  $$\boxed{130}$$
  \end{minipage}

  \vspace{0.08in}

  \textbf{Judgement by Auxiliary Model} \\
  \fbox{\begin{minipage}{0.96\textwidth}
  \textbf{[TASK]}\\[2pt]
  The task is to determine the total number of students in a senior class by applying the \textbf{principle of inclusion-exclusion} to the given data about students taking history and science. \\[4pt]
  \textbf{[RESPONSE\_1]}\\[2pt]
  The first response correctly identifies the problem as a classic inclusion-exclusion problem and applies the formula $|H \cup S| = |H| + |S| - |H \cap S|$. It calculates the result step-by-step: (1)~adds the number of students taking history and science; (2)~subtracts the number of students taking both, to correct for double-counting; (3)~arrives at the final answer, 130. \\[4pt]
  \textbf{[RESPONSE\_2]}\\[2pt]
  The second response also correctly identifies the problem and applies the same inclusion-exclusion formula. It reiterates the steps in a \textcolor{red}{slightly different format but arrives at the same conclusion}: (1)~adds the number of students taking history and science; (2)~subtracts the number of students taking both; (3)~calculates the final result as 130. \\[4pt]
  \textbf{[Comparison]}\\[2pt]
  Both responses follow the \textcolor{red}{\textbf{same pattern}} in solving the problem. They both:\\
  \textbullet\ Define the sets (History and Science).\\
  \textbullet\ Use the inclusion-exclusion formula.\\
  \textbullet\ Apply the formula step-by-step.\\
  \textbullet\ Arrive at the same final answer of 130. \\[4pt]
  \textbf{[Judgement]}\\[2pt]
  \textcolor{red}{\textbf{[YES]}}
  \end{minipage}}
  \caption{An example of pairwise comparison on the MATH dataset. The auxiliary model Qwen3-0.6B-AUX determines that the two responses follow the \emph{same} pattern: although Response~1 uses set notation and Response~2 a plain-word formula, both solve the problem with the same inclusion-exclusion reasoning.}
  \label{fig:pairwise_comparison_math}
\end{figure*}

\begin{figure*}[t]
  \centering
  \small

  \textbf{Task (Codeforces)} \\
  \fbox{\begin{minipage}{0.96\textwidth}
  \textbf{Title:} Eliminating Balls With Merging (Hard Version) \\
  \textbf{Description:} You are given $n$ balls in a row, where ball $i$ holds a value $a_i$ (here $x=1$). For each $i$, starting from the set $S=\{1,\dots,i\}$, you repeatedly pick an element $l\in S$ that is not the largest together with its successor $r$: the ball with the larger value absorbs the smaller one, and on a tie either ball may be removed. $f(i)$ counts the indices $j$ that can be the sole survivor of $S$ after exactly $i-1$ operations. Output $f(i)$ for every $i$ from $x$ to $n$. \\
  \emph{(Input/output formats omitted for brevity.)}
  \end{minipage}}

  \vspace{0.08in}

  \begin{minipage}[t]{0.48\textwidth}
  \textbf{Response 1} \\
  To solve this problem, we need to simulate the process of merging balls according to the given rules and count the number of times we can obtain a set $S=\{j\}$ after performing the operations exactly $i-1$ times. Here's a step-by-step approach to achieve this: \\
  1. \textbf{Understand the Problem:} for each $i$ from $x$ to $n$, determine how many times a single-element set can be obtained. \\
  2. \textbf{Merging Operations:} for each $i$, simulate the merging process $i-1$ times, each time selecting an element $l$ and its successor $r$. \\
  3. \textbf{Counting Obtained Sets:} count the number of times a set $S=\{j\}$ results. \\
  Here's the Python code to implement this:

  {\fontsize{7}{7.5}\selectfont
\begin{alltt}
from itertools import product

for i in range(x, n + 1):
    count = 0
    \textcolor{red}{# try EVERY tie-breaking choice sequence}
    \textcolor{red}{for choices in product([0,1], repeat=i-1):}
        S = list(range(1, n + 1))
        for j in range(i - 1):
            l = S[j]
            r = min(v for v in S if v > l)
            if a[l-1] > a[r-1]:
                a[l-1] += a[r-1]; S.remove(r)
            elif a[l-1] < a[r-1]:
                a[r-1] += a[l-1]; S.remove(l)
            elif choices[j] == 0:   # tie
                a[r-1] += a[l-1]; S.remove(l)
            else:                   # tie
                a[l-1] += a[r-1]; S.remove(r)
        if S == [i]:
            count += 1
    result.append(count)
\end{alltt}
  }
  \end{minipage}
  \hfill
  \begin{minipage}[t]{0.48\textwidth}
  \textbf{Response 2} \\
  To solve this problem, we need to simulate the process of merging balls according to the given rules and determine, for each $i$ from $x$ to $n$, how many times it is possible to obtain $S=\{i\}$ after performing the operations exactly $i-1$ times. Here's a step-by-step approach to solve this problem: \\
  1. \textbf{Understand the Operation:} for each $i$, simulate the merging process, repeatedly selecting an element $l$ from $S$ that is not the largest. \\
  2. \textbf{Determine $f(i)$:} for each $i$, count how many times it is possible to obtain $S=\{i\}$. \\
  Here's the Python code to implement this:

  {\fontsize{7}{7.5}\selectfont
\begin{alltt}
from collections import deque

def merge_balls(n, a):
    possible = [False] * (n + 1)
    possible[1] = True
    for i in range(1, n):
        new = [False] * (n + 1)
        for j in range(1, i + 1):
            if not possible[j]:
                continue
            S0 = list(range(1, i + 1))
            \textcolor{red}{queue = deque([(S0, a)])}
            \textcolor{red}{visited = set([tuple(S0)])}
            while queue:            # BFS
                S, av = queue.popleft()
                if S == [j]:
                    new[j] = True
                    continue
                # expand: apply the merge rule
                for nS, na in expand(S, av):
                    if tuple(nS) not in visited:
                        visited.add(tuple(nS))
                        queue.append((nS, na))
        possible = new
    return possible
\end{alltt}
  }
  \end{minipage}

  \vspace{0.08in}

  \textbf{Judgement by Auxiliary Model} \\
  \fbox{\begin{minipage}{0.96\textwidth}
  \textbf{[TASK]}\\[2pt]
  The task is to solve a programming problem where for each test case, you must simulate a merging process on a list of balls and count how many times a set of size~1 can be achieved after performing the merging operation exactly $i-1$ times for each $i$ from $x$ to $n$. The problem requires a simulation approach due to the complexity and large input size constraints. \\[4pt]
  \textbf{[RESPONSE\_1]}\\[2pt]
  The first response uses a brute-force simulation approach. For each test case, it simulates the merging process $i-1$ times for each $i$ from $x$ to $n$ using nested loops. It then iterates over all possible sequences of choices (0 or 1) for each merging step and simulates the process for each sequence. It uses \texttt{itertools} to generate all combinations of choices for the $i-1$ merging steps, and for each step, it simulates the merging operation and updates the values accordingly. \\[4pt]
  \textbf{[RESPONSE\_2]}\\[2pt]
  The second response uses a different simulation approach. It initializes a list of possible states and uses a queue-based approach to simulate the merging process. It maintains a set of visited states to avoid recomputation and checks if a set of size~1 has been achieved for each $i$. This is a more optimized and state-based simulation, which is suitable for large inputs. \\[4pt]
  \textbf{[Comparison]}\\[2pt]
  The two responses follow different patterns. RESPONSE\_1 uses a \textcolor{red}{brute-force simulation} with nested loops and combinations of choices, which is inefficient for large inputs. RESPONSE\_2 uses a more optimized and \textcolor{red}{state-based simulation} with a queue and visited set, which is more suitable for the problem's constraints. \\[4pt]
  \textbf{[Judgement]}\\[2pt]
  \textcolor{red}{\textbf{[NO]}}
  \end{minipage}}
  \caption{An example of pairwise comparison on the Codeforces dataset. The auxiliary model Qwen3-0.6B-AUX determines that the two responses follow \emph{different} patterns: Response~1 enumerates all tie-breaking choices by brute force, while Response~2 explores reachable states with a queue.}
  \label{fig:pairwise_comparison_codeforces}
\end{figure*}

\end{document}